%% file: root.tex
\documentclass[letterpaper, 10 pt, conference]{ieeeconf}  % Comment this line out if you need a4paper

\IEEEoverridecommandlockouts                              % This command is only needed if 
\usepackage{colortbl}
\usepackage{graphicx} % for method figures
\usepackage{amsmath}
\usepackage{amssymb}

\title{\LARGE \bf
RewriteSLAM: Rewriting Visual Memory for a Changing World
}

\author{Chang Sun$^{1}$, Yijun Yuan$^{1,\dagger}$, Zhijian Fang$^{2}$, Weibang Wang$^{1}$,\\
Weicheng Zheng$^{1}$, Junhao Huang$^{1}$, Minghui Qin$^{3,4}$, Yicheng Yao$^{1}$, Hang Zhao$^{1,\dagger}$%
\thanks{$^{1}$IIIS, Tsinghua University, Beijing, China.\newline
    {\tt\small \{sc24, yuanyj, hangzhao\}@mail.tsinghua.edu.cn}}%
\thanks{$^{2}$Harbin Institute of Technology, Harbin, China.}%
\thanks{$^{3}$Shanghai Qi Zhi Institute, Shanghai, China.}%
\thanks{$^{4}$Shanghai Jiao Tong University, Shanghai, China.}%
\thanks{$^{\dagger}$\,Equal advising.}%
}

\begin{document}

% Place the full-width teaser between the title and the two text columns.
\makeatletter
\IEEEaftertitletext{%
    \vspace{-6bp}%
    \begin{minipage}{\textwidth}
        \def\@captype{figure}%
        \input{tex/teaser}    \end{minipage}\smallskip%
}
\makeatother
\maketitle
\thispagestyle{empty}
\pagestyle{empty}

%%%%%%%%%%%%%%%%%%%%%%%%%%%%%%%%%%%%%%%%%%%%%%%%%%%%%%%%%%%%%%%%%%%%%%%%%%%%%%%%
\begin{abstract}
When the world changes, sparse new observations reveal outdated geometry but cover only part of the previously mapped scene. 
Existing SLAM systems may retain obsolete geometry or discard valid structure when updating the map. 
We introduce \textbf{RewriteSLAM}, a visual SLAM framework that maintains a compact, evolving map by rewriting historical visual memory in place.
Rather than accumulating redundant keyframes, it updates stored view features from new observations and relative poses while keeping the image encoder and SLAM backbone frozen.
The rewritten memory continuously supports localization and mapping without revisiting historical viewpoints. 
RewriteSLAM updates both new foreground and exposed background from sparse observations, and outperforms full keyframe accumulation in changed-region reconstruction and revisit relocalization with fewer views and lower memory.
\end{abstract}

%%%%%%%%%%%%%%%%%%%%%%%%%%%%%%%%%%%%%%%%%%%%%%%%%%%%%%%%%%%%%%%%%%%%%%%%%%%%%%%%
\input{tex/intro}

\input{tex/related_work}

\input{tex/method}

\input{tex/exp}

\input{tex/conclusion}

\input{tex/appendix}

%%%%%%%%%%%%%%%%%%%%%%%%%%%%%%%%%%%%%%%%%%%%%%%%%%%%%%%%%%%%%%%%%%%%%%%%%%%%%%%%

\bibliographystyle{unsrt}
\bibliography{ref}

\end{document}

%% file: tex/teaser.tex
\centering
\includegraphics[width=\linewidth]{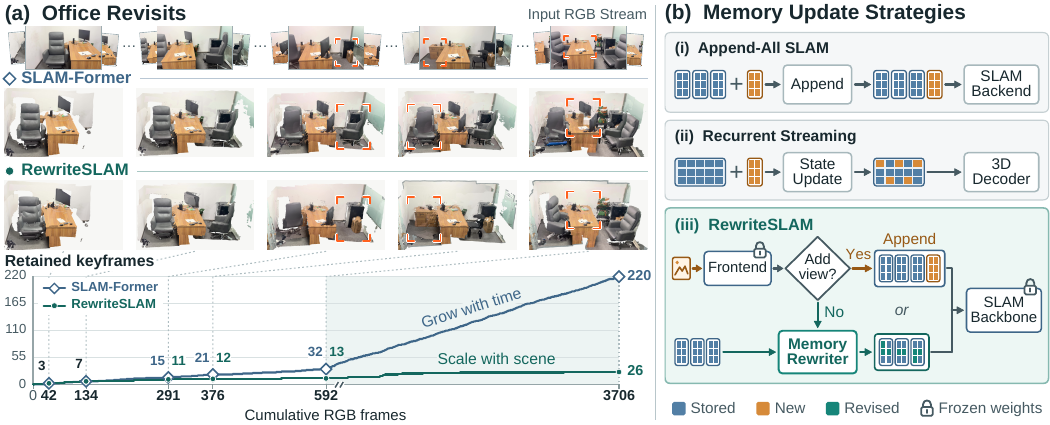}
\par
\caption{(a)~Across office revisits, SLAM-Former accumulates keyframes and retains obsolete chairs alongside new geometry, whereas RewriteSLAM keeps memory compact and reflects each layout change. (b)~Unlike (i)~append-all SLAM or (ii)~recurrent streaming, (iii)~RewriteSLAM selectively appends views or rewrites stored features in place.}
\label{fig:teaser}

%% file: tex/intro.tex
\section{INTRODUCTION}
\label{sec:introduction}

Long-term robot operation benefits from maintaining a persistent map as environments change, yet across repeated visits, a robot typically covers only part of the scene at a time. A few local observations may reveal moved objects and newly exposed surfaces, while the rest of the map still relies on earlier views. Continued localization and mapping require an up-to-date representation of the scene rather than a growing history of past states. The goal is therefore to incorporate observed changes and preserve valid historical structure while keeping the map compact over time.

Recent simultaneous localization and mapping (SLAM) systems use learned geometric priors~\cite{wang2024dust3r,wang2025vggt,wang2026pi3} for camera tracking and dense mapping~\cite{murai2025mast3rslam,maggio2026vggtslam2}. Unified transformer architectures retain visual features from historical views as memory to jointly refine camera poses and scene geometry~\cite{yuan2026slamformer,fang2026slamformerinfty}. However, observations before and after a scene change can support incompatible surfaces, so geometric refinement does not necessarily produce a map of the current scene. Newly appended observations may reconstruct exposed background while historical features continue to support obsolete foreground geometry that can occlude~it~(Fig.~\ref{fig:teaser}(a)).

A historical view can retain useful spatial information even when local changes invalidate part of its content. Yet sparse revisits capture these changes from new viewpoints without providing images at the original viewpoints. The challenge is to combine these off-pose observations with existing memory to infer updated features for historical views.

To address this challenge, we introduce \emph{RewriteSLAM}: rather than relying solely on view accumulation or shared-state updates (Fig.~\ref{fig:teaser}(b)(i)--(ii)), it selectively appends new views or rewrites historical visual memory in place (Fig.~\ref{fig:teaser}(b)(iii)). Its rewriter, a pose-conditioned transformer decoder, jointly processes stored DINOv2 features~\cite{oquab2024dinov2} with those from sparse local observations to predict residual updates (Fig.~\ref{fig:method_overview}). Trained with paired-image feature targets and geometric supervision on decoded poses and structure, it approximates what the image encoder would extract at historical camera poses in the current scene.

Integrated into the SLAM backend, the rewriter preserves the existing feature interface while keeping both the image encoder and SLAM backbone frozen.
At inference, it revises stored memory in place using new RGB observations and estimated poses; the updated features persist for subsequent rewrites as RewriteSLAM refreshes geometry, poses, and tracking caches within a single evolving map.

With sparse observations, RewriteSLAM incorporates new foreground into the map and recovers newly exposed background more accurately than dense SLAM, Gaussian mapping, and recurrent streaming baselines. During continuous SLAM, it retains fewer views than SLAM-Former~\cite{yuan2026slamformer} with full keyframe accumulation while achieving a higher F-score in changed regions.

Our main contributions are:
\begin{itemize}
    \item Formulating a new task in a changing world for long-term SLAM. The key challenge is to keep maps up to date while reducing redundancy in visual memory.
    \item RewriteSLAM, a visual SLAM framework that couples observation routing with a pose-conditioned decoder to infer updated historical features in place from sparse, off-pose observations.
    \item A two-stage training strategy for feature alignment and 3D geometric accuracy: Stage~1 matches rewritten memory to current-scene encodings. Stage~2 supervises decoded geometry and poses alongside short rollouts for sequential consistency.
\end{itemize}

%% file: tex/related_work.tex
\section{RELATED WORK}
\label{sec:related_work}

\subsection{Dynamic and Long-Term Map Maintenance}

Mapping in dynamic environments often focuses on recovering static structure despite object motion. DynaSLAM~\cite{bescos2018dynaslam} filters moving content, while ReFusion~\cite{palazzolo2019refusion} also clears obsolete TSDF surfaces using accumulated free-space evidence.

Long-term maintenance additionally addresses persistent changes between observations. Khronos~\cite{schmid2024khronos} unifies motion tracking and long-term change reasoning in a spatio-temporal map. For Gaussian representations, CL-Splats~\cite{ackermann2025clsplats} updates changed regions from sparse captures through local optimization. GaME~\cite{yugay2026game} adds, removes, and optimizes Gaussians while masking stale regions within historical keyframes to retain valid constraints. 

Rather than modifying explicit 3D geometry, RewriteSLAM incorporates scene changes into the latent visual features from which the map is decoded.

\subsection{Geometric Foundation Models}

DUSt3R~\cite{wang2024dust3r} formulates reconstruction as pointmap regression from image pairs. VGGT~\cite{wang2025vggt} and $\pi^3$~\cite{wang2026pi3} extend this paradigm to jointly predict camera poses and dense geometry from multiple views.

These learned priors have also enabled dense SLAM. MASt3R-SLAM~\cite{murai2025mast3rslam} combines pairwise reconstruction with tracking, fusion, and global optimization, while VGGT-SLAM~2.0~\cite{maggio2026vggtslam2} aligns reconstructed submaps through factor-graph optimization. SLAM-Former~\cite{yuan2026slamformer} integrates frontend tracking and mapping with backend refinement of map features and poses within one transformer. SLAMFormer-$\infty$~\cite{fang2026slamformerinfty} extends joint refinement to long sequences using memory conditioning and pose--geometry graph optimization. 
Such refinement targets geometric consistency among recorded views, without explicitly updating historical encoder features to reflect subsequent scene changes.

Building on these learned SLAM systems, RewriteSLAM introduces a memory rewriter that revises these encoder features while keeping the SLAM backbone frozen.

\subsection{Persistent Memory for Streaming Reconstruction}

Streaming reconstruction uses different memory structures to retain information across observations. CUT3R~\cite{wang2025cut3r} maintains a recurrent state that also supports queries at unobserved viewpoints, whereas Point3R~\cite{wu2025point3r} associates features with explicit 3D positions and aggregates nearby observations.

TTT3R~\cite{chen2026ttt3r} and FILT3R~\cite{jin2026filt3r} regulate updates to a shared recurrent state through alignment confidence and per-token Kalman-style gains, respectively. FILT3R also uses adaptive process noise to respond to scene changes. 

Unlike shared-state streaming models, RewriteSLAM indexes memory by camera view, either appending incoming keyframes or buffering them to condition in-place rewrites of retained entries.

%% file: tex/method.tex
\section{METHODOLOGY}
\label{sec:method}

\subsection{Problem Formulation}
\label{sec:method_problem}

We consider long-term visual SLAM under persistent scene changes, aiming to keep dense maps up to date and visual memory compact. Given an RGB stream, RewriteSLAM maintains view-indexed visual memory $\mathbf{H}=(\mathbf{H}_i)_{i=1}^{M}$ with camera-to-world poses $\mathbf{T}_i$. Each entry is initialized from a historical keyframe as $\mathbf{H}_i=f_{\mathrm{enc}}(\mathbf{I}_i)$ by a visual encoder $f_{\mathrm{enc}}$ and subsequently evolves as the scene changes. Given $K$ new observations with encoded features $\mathbf{C}=(\mathbf{C}_j)_{j=1}^{K}$ and frontend-estimated poses $\mathbf{T}_j^c$, we seek updated memory $\mathbf{H}^{+}$ that reflects observed changes while retaining unchanged structure for continued tracking and mapping.

\begin{figure*}[t]
    \centering
    \includegraphics[width=\textwidth]{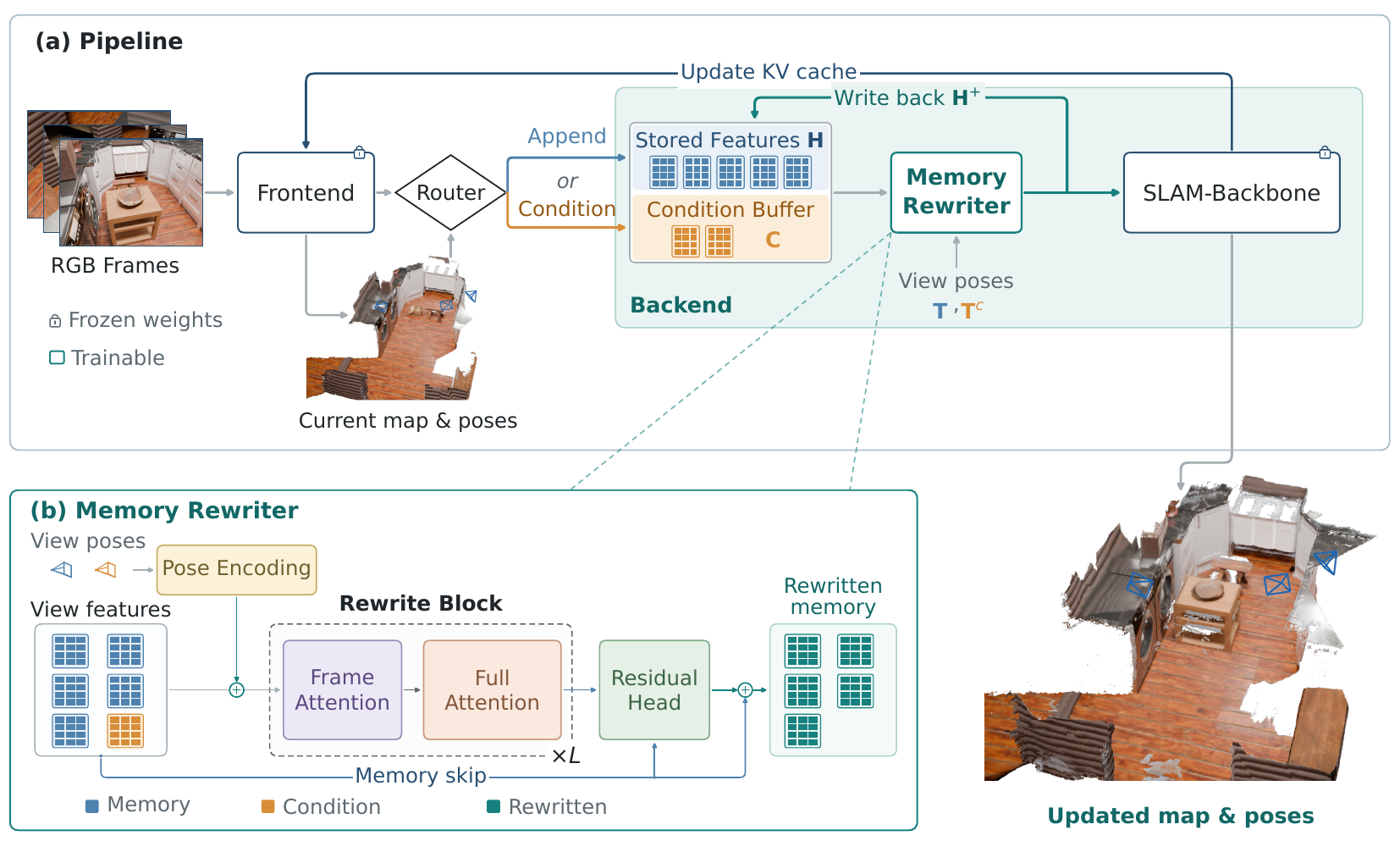}
    \caption{Overview of RewriteSLAM. (a) The frontend tracks RGB frames. The router appends keyframes or buffers them as conditions. The backend rewrites memory in place and uses the frozen SLAM backbone to refresh map geometry, poses, and the frontend KV cache. (b) Pose-conditioned features pass through repeated Frame Attention and Full Attention blocks, followed by a residual head that predicts memory updates.}
    \label{fig:method_overview}
\end{figure*}

\subsection{RewriteSLAM Framework}
\label{sec:method_readout}
\label{sec:method_online}

As shown in Fig.~\ref{fig:method_overview}(a), RewriteSLAM unifies a frozen SLAM frontend, a memory router, and a rewrite-enabled SLAM backend. The frontend tracks incoming RGB frames, and the router either appends keyframes to memory or buffers them as conditions for the next rewrite. Periodically, the backend rewrites stored features in place and decodes them with the frozen SLAM backbone to refresh map geometry and camera poses, feeding updated key-value (KV) caches back to the frontend for subsequent tracking.

\subsubsection{Observation routing}
From frontend poses and pointmaps, the router assesses whether current surfaces can be represented at retained viewpoints.
Reprojection and visibility checks establish support for unchanged surfaces and new foreground, while background behind stored geometry is supported when free-space evidence indicates removal of the historical occluder.
Following the routing branch in Fig.~\ref{fig:method_overview}(a), keyframes with substantial unrepresented content or insufficient geometric support are appended to memory; otherwise, their features $\mathbf{C}_j$ and poses $\mathbf{T}_j^c$ are buffered as conditions.
Geometric tests and routing thresholds are detailed in Appendix Sec.~\ref{app:router}.

\subsubsection{In-place rewrite and map refresh}
During periodic map refreshes, the rewriter (Sec.~\ref{sec:method_rewrite}) updates stored memory to $\mathbf{H}^{+}$ from the buffered conditions, their cached frontend poses, and the stored memory poses. The frozen SLAM-Former~\cite{yuan2026slamformer} decodes $\mathbf{H}^{+}$ through its causal pass $f_{\mathrm{causal}}$, full-attention pass $f_{\mathrm{full}}$, and task-specific heads $h$ as
\begin{equation}
    \begin{aligned}
        (\mathbf{F}^{+},\mathbf{K}^{+})
            &= f_{\mathrm{full}} \circ f_{\mathrm{causal}}(\mathbf{H}^{+}),\\
        (\hat{\mathbf{T}},\hat{\mathbf{P}})
            &= h(\mathbf{F}^{+}),
    \end{aligned}
    \label{eq:memory_readout}
\end{equation}
where $\mathbf{F}^{+}$ are map features, $\mathbf{K}^{+}$ are the KV caches fed back to the frontend to track subsequent frames, and $\hat{\mathbf{T}}$ and $\hat{\mathbf{P}}$ contain predicted poses and local pointmaps. A similarity transform aligns the refreshed map to the preceding state to maintain coordinate-frame and scale continuity, and the rewritten features overwrite stored memory ($\mathbf{H}\leftarrow\mathbf{H}^{+}$).

\subsection{Pose-Conditioned Memory Rewriter}
\label{sec:method_rewrite}

Memory and conditioning features $\mathbf{H}_i,\mathbf{C}_j\in\mathbb{R}^{N\times d}$ contain $N$ patch tokens of dimension $d$ in the frozen DINOv2 feature space~\cite{oquab2024dinov2}. We initialize a separate rewrite decoder from pretrained SLAM-Former~\cite{yuan2026slamformer} to reuse its spatial reasoning over these features. It repeats $L$ pairs of within-view self-attention (\emph{Frame Attention}) and full self-attention across memory and conditioning views (\emph{Full Attention}), without a causal mask (Fig.~\ref{fig:method_overview}(b)).

We embed camera poses relative to the first memory view:
\begin{equation}
    \begin{aligned}
        \tilde{\mathbf{H}}_i &= \mathbf{H}_i+
            f_{\mathrm{pose}}(\mathbf{T}_1^{-1}\mathbf{T}_i),\\
        \tilde{\mathbf{C}}_j &= \mathbf{C}_j+
            f_{\mathrm{pose}}(\mathbf{T}_1^{-1}\mathbf{T}_j^c).
    \end{aligned}
    \label{eq:rewrite_tokens}
\end{equation}
Here $f_{\mathrm{pose}}$ is a multilayer perceptron (MLP) that maps the top $3\times4$ entries of a relative transform to a $d$-dimensional embedding, broadcast over the view's patches. Memory views use the original frozen register tokens, while conditioning views use a separate learned register bank.

\input{tex/tables/sparse_updates}

Writing $f_{\mathrm{rw}}$ for the decoder with register tokens, we obtain memory contexts $\mathbf{U}=(\mathbf{U}_i)_{i=1}^{M}$ (discarding conditioning-view and register outputs) and predict residual updates:
\begin{equation}
    \begin{aligned}
        \mathbf{U} &= f_{\mathrm{rw}}
            (\tilde{\mathbf{H}},\tilde{\mathbf{C}}),\\
        \mathbf{H}_i^{+} = \mathbf{H}_i+
            &g\!\left([\operatorname{LayerNorm}(\mathbf{U}_i)
                \,\Vert\,\mathbf{H}_i]\right).
    \end{aligned}
    \label{eq:memory_rewrite}
\end{equation}
Each $\mathbf{U}_i$ concatenates patch outputs from the final two attention blocks. Here $[\cdot\,\Vert\,  \cdot]$ denotes channel concatenation, and $g$ is a patchwise two-layer MLP. The head combines decoder context with the input memory before pose conditioning to predict a residual in the encoder feature space. 

\subsection{Two-Stage Training Strategy}
\label{sec:method_training}

We train only the rewriter with ground-truth poses on two data sources: paired scene edits $D_{\mathrm{pair}}$ provide matched pre- and post-change views with 3D targets, while registered real revisits $D_{\mathrm{real}}$ supply 3D targets without matched current images at historical poses.
To anchor updates within the frozen feature space, \emph{paired-feature pretraining} first aligns rewritten memory with current-scene encodings on $D_{\mathrm{pair}}$.
However, feature matching alone cannot guarantee 3D accuracy, bridge the sim-to-real gap, or prevent feature drift across repeated rewrites.
\emph{Geometry-guided fine-tuning} therefore backpropagates geometric losses through the frozen SLAM-Former on both sources with short rollouts, while retaining paired feature supervision to preserve this alignment.

\subsubsection{Paired feature supervision}
Paired contexts may mix historical (edited or unchanged) and already-current entries in $\mathbf{H}$ alongside conditioning views $\mathbf{C}$. For each paired entry, the current image $\mathbf{I}_i^\star$ at its pose defines the target $\mathbf{H}_i^\star=f_{\mathrm{enc}}(\mathbf{I}_i^\star)$, with channel-averaged SmoothL1 patch error $e_{ip}=\rho_\beta(\mathbf{H}_{ip}^{+}-\mathbf{H}_{ip}^\star)$. In edited historical entries, edit masks partition patches into core, ring, and outside regions $S_r$ ($r\in\{\mathrm{core},\mathrm{ring},\mathrm{out}\}$). Visibility weights $v_{ip}\in[0,1]$ measure conditioning support by reprojecting target surfaces into conditioning views. For each nonempty region $S_r$,
\begin{equation}
    \bar e_r =
    \frac{\sum_{(i,p)\in S_r}v_{ip}e_{ip}}
         {|S_r|},
    \label{eq:feature_region_loss}
\end{equation}
where normalizing by $|S_r|$ weakens supervision under limited visibility. Adding $L_{\mathrm{cur}}$ and $L_{\mathrm{id}}$ to penalize deviations from clean targets on already-current entries and verified unchanged (identical-pair) historical entries yields
\begin{equation}
    L_{\mathrm{lat}}
    =\sum_{r:\,S_r\ne\varnothing} w_r\bar e_r
     +w_{\mathrm{cur}}L_{\mathrm{cur}}
     +w_{\mathrm{id}}L_{\mathrm{id}} .
    \label{eq:latent_loss}
\end{equation}

\subsubsection{Geometric supervision}
On both data sources, we supervise the geometry and camera poses predicted by SLAM-Former against available 3D targets using
{\small
\begin{equation}
    L_{\mathrm{geo}}
    =L_{\mathrm{depth}}
      +w_{\mathrm{grad}}L_{\mathrm{grad}}
      +w_{\mathrm{point}}L_{\mathrm{point}}
      +w_{\mathrm{pose}}L_{\mathrm{pose}} .
    \label{eq:geometry_loss}
\end{equation}
}
Here $L_{\mathrm{depth}}$ and $L_{\mathrm{grad}}$ supervise per-view depth and depth gradients in and around edited regions, while $L_{\mathrm{point}}$ and $L_{\mathrm{pose}}$ enforce multi-view consistency via common-frame pointmaps and pairwise relative poses. For each readout, a single differentiable scale aligns predicted geometry and camera translations to their targets.

\subsubsection{Geometry-guided fine-tuning}
Fine-tuning mixes single-step contexts with short rollouts that reuse predicted memory in subsequent rewrites, propagating gradients only through the final step. In paired rollouts, supervising this final step against clean target encodings penalizes accumulated drift, with feature and geometric targets updated across scene events. In separate all-current episodes, clean current-scene encodings serve as both memory input and target, and only the fixed-point regularizer $L_{\mathrm{fp}}$ is applied to encourage identity updates. Averaging applicable losses over sampled contexts $c$ at update step $t$ yields
\begin{equation}
    L_{\mathrm{ft}}=\mathbb{E}_{c}\big[L_{\mathrm{lat}}^{(c)}
    +\lambda_{\mathrm{fp}}L_{\mathrm{fp}}^{(c)}
    +\lambda_{\mathrm{geo}}(t)w_cL_{\mathrm{geo}}^{(c)}\big],
    \label{eq:training_loss}
\end{equation}
where $w_c$ weights geometric supervision by data source. Visibility weighting, loss reductions, weights, and schedules are detailed in Appendix Sec.~\ref{app:training} and Table~\ref{tab:app_parameters}.

%% file: tex/tables/sparse_updates.tex
\begin{table*}[t]
\centering
\caption{Sparse update scores (\%). Shading marks the two primary metrics. Exposed background and new foreground cover 12 and 25 of 30 MultiScan cases (11 rooms each) and 20 and 19 of 20 HSSD cases, respectively. See Appendix Sec.~\ref{app:evaluation} for export settings.}
\label{tab:sparse_updates}
\small\setlength{\tabcolsep}{1.3pt}
\begin{tabular*}{\textwidth}{@{\extracolsep{\fill}}l c
    *{2}{>{\columncolor[gray]{0.92}}c} cc
    *{2}{>{\columncolor[gray]{0.92}}c} cc@{}}
\hline
& & \multicolumn{4}{c}{MultiScan (10~cm)} & \multicolumn{4}{c}{HSSD (5~cm)}\\
\cline{3-6}\cline{7-10}
& & \multicolumn{3}{c}{Depth accuracy $\uparrow$} & & \multicolumn{3}{c}{Depth accuracy $\uparrow$} &\\
\cline{3-5}\cline{7-9}
Method & \shortstack{Input views\\(old + new)} & \shortstack{Exposed\\background} & \shortstack{New\\foreground} & \shortstack{Unchanged\\surfaces} & \shortstack{3D map\\F-score $\uparrow$} & \shortstack{Exposed\\background} & \shortstack{New\\foreground} & \shortstack{Unchanged\\surfaces} & \shortstack{3D map\\F-score $\uparrow$}\\
\hline
CUT3R (final-state) & 48+9 & 45.26 & 53.47 & 68.37 & 76.99 & 24.06 & 11.59 & 37.06 & 50.79\\
TTT3R (final-state) & 48+9 & 26.82 & 49.55 & 86.65 & 91.23 & 21.87 & 19.05 & 63.37 & 70.90\\
FILT3R (final-state) & 48+9 & 11.69 & 40.81 & 88.42 & 90.03 & 8.09 & 16.57 & 64.81 & 69.77\\
SLAM-Former + GaME~(3DGS) & 48+9 & 1.72 & 64.24 & 77.59 & 92.18 & 1.72 & 31.09 & 48.67 & 69.49\\
\hline
SLAM-Former (native) & 11+1 & 21.01 & 34.40 & \textbf{95.36} & 93.19 & 1.63 & 33.06 & \textbf{87.41} & 83.74\\
SLAM-Former (all points) & 11+1 & 0.86 & \textbf{79.47} & 93.66 & 96.37 & 0.11 & 49.34 & 76.77 & 80.76\\
MASt3R-SLAM & 11+1 & 0.63 & 60.78 & 95.05 & \textbf{96.44} & 0.36 & 33.17 & 65.93 & 76.38\\
VGGT-SLAM 2 (native) & 11+1 & 15.05 & 18.02 & 83.52 & 90.62 & 9.38 & 16.28 & 78.69 & 77.45\\
VGGT-SLAM 2 (all points) & 11+1 & 0.20 & 77.19 & 92.51 & 95.39 & 0.08 & \textbf{58.69} & 82.25 & \textbf{84.53}\\
CUT3R (final-state) & 11+1 & 13.32 & 17.26 & 90.69 & 90.58 & 6.30 & 10.57 & 55.94 & 62.73\\
\hline
RewriteSLAM (Stage~1) & 11+1 & 32.12 & 43.87 & 95.22 & 93.75 & 47.34 & 40.57 & 82.09 & 81.38\\
\textbf{RewriteSLAM (Ours)} & 11+1 & \textbf{74.23} & 78.06 & 92.25 & 95.37 & \textbf{56.64} & 51.86 & 82.86 & 84.47\\
\hline
\end{tabular*}
\end{table*}

%% file: tex/exp.tex
\section{EXPERIMENTS}
\label{sec:experiments}

\input{tex/figures/b2_memory_update}

\subsection{Experimental Setup}
\label{sec:exp_setup}

\noindent\textbf{Implementation and training.}
We instantiate RewriteSLAM with a frozen SLAM-Former backbone~\cite{yuan2026slamformer} and a separate 36-block rewrite decoder over frozen DINOv2 features. Stage~1 pretrains on 15,395 paired sequences: 12,320 from SceneEdit3D-15K~\cite{zhu2026jointedit3d} and 3,075 generated from ScanNet~\cite{dai2017scannet} and Hypersim~\cite{roberts2021hypersim} by editing 3D object layouts. Rendering objects into RGB-D views along identical camera trajectories yields paired views and masks for additions, removals, and relocations. We select the 23k-update checkpoint by validation error and fine-tune it for 6k updates, adding registered 3RScan~\cite{wald2019rio} and MultiScan~\cite{mao2022multiscan} revisits.

\noindent\textbf{Baselines.}
We compare against dense SLAM systems (SLAM-Former~\cite{yuan2026slamformer}, MASt3R-SLAM~\cite{murai2025mast3rslam}, and VGGT-SLAM~2~\cite{maggio2026vggtslam2}), recurrent streaming models (CUT3R~\cite{wang2025cut3r}, TTT3R~\cite{chen2026ttt3r}, and FILT3R~\cite{jin2026filt3r}), and SLAM-Former + GaME~\cite{yugay2026game} for Gaussian map maintenance. Routing settings and evaluation protocols appear in Appendix Secs.~\ref{app:router} and~\ref{app:evaluation}.

\subsection{Single-Step Sparse Map Updates}
\label{sec:exp_sparse}
Table~\ref{tab:sparse_updates} evaluates updating an 11-view historical map from one current observation across 12 held-out MultiScan rooms and 10 rendered HSSD scenes~\cite{khanna2024hssd}, scoring depth accuracy in eight held-out views and 3D map F-score on supported geometry. RewriteSLAM leads exposed-background recovery (74.23\% on MultiScan, 56.64\% on HSSD), reaches 78.06\% and 51.86\% on new foreground, and maintains over 82\% accuracy on unchanged surfaces. Using only $11+1$ views, it outperforms all four $48+9$ baselines and $11+1$ CUT3R on every metric.

Append-based SLAM faces a sharp filtering trade-off: exporting all valid points yields high new-foreground accuracy (79.47\% for SLAM-Former on MultiScan, 58.69\% for VGGT-SLAM~2 on HSSD), yet unrevised historical views occlude query rays and keep exposed-background accuracy below 1\%. Conversely, native filtering still leaves it below 22\% while dropping new-foreground accuracy below 35\%. By modifying stored features directly, RewriteSLAM avoids this trade-off and propagates both new foreground and exposed background back to its 11 historical viewpoints.

\input{tex/tables/continuous}
\input{tex/tables/revisits}

\subsection{Adapting a Compact Map}
\label{sec:exp_continuous}
We next evaluate continuous mapping on 20 HSSD sequences across three 600-frame phases: initial, modified, and restored layouts (Table~\ref{tab:continuous}). RewriteSLAM leads all methods at 81.20\% mean changed-region F-score and ends each sequence with 29.65 views on average, roughly 64\% fewer than SLAM-Former's 81.75. Compared with SLAM-Former, RewriteSLAM achieves lower completeness error and online ATE; its F-score margin peaks after the change (80.19\% vs.\ 73.83\%) and shrinks once the initial layout returns.

Both CUT3R and TTT3R trail RewriteSLAM on 169 subsampled frames and deteriorate sharply over full 1,800-frame streams. Among full-stream recurrent models, FILT3R leads in F-score and ATE and is thus evaluated on OpenLORIS. In Fig.~\ref{fig:b2_memory_update}, subsampled TTT3R removes the chair in~(c) but corrupts surrounding geometry in~(a,b); VGGT-SLAM~2 leaves stale foreground in~(b,c). RewriteSLAM cleanly clears obsolete surfaces and reconstructs added or relocated objects.

\subsection{Reconstruction and Localization Across Real Revisits}
\label{sec:exp_revisits}
Table~\ref{tab:revisits} evaluates visit-end reconstruction and online localization across seven sequential OpenLORIS office visits totaling 6,748 RGB frames~\cite{shi2020openloris}. Across the six revisits, RewriteSLAM leads all baselines in visible-map Chamfer distance at 9.51\,cm and median recovery delay at 9.07\,s, improving upon full keyframe accumulation with SLAM-Former. Among methods with full revisit coverage, RewriteSLAM trails full accumulation in ATE at 45.79 versus 39.49\,cm while remaining well below FILT3R; MASt3R-SLAM attains a lower ATE only across five revisits.

RewriteSLAM retains only 81 of 224 motion keyframes, reducing the retained view count by 63.8\% relative to full accumulation. As shown in Fig.~\ref{fig:b3_runtime}, curbing view growth slows non-update keyframe latency growth and keeps periodic map updates substantially faster than full accumulation.

\input{tex/figures/b3_runtime}

\subsection{Ablation Study}
\label{sec:exp_ablation}

\noindent\textbf{In-place memory rewriting.}
We compare RewriteSLAM with the routing-only control NoRewrite + Router under nearly identical retained view counts. On HSSD, rewriting raises the post-change F-score from 49.90\% to 80.19\%, outperforming routing alone on 19 of 20 sequences. It also lifts the two-endpoint mean F-score from 69.01\% to 81.20\%, removing obsolete foreground in Fig.~\ref{fig:b2_memory_update}(b,c). On OpenLORIS, RewriteSLAM retains 81 keyframes versus 79 for routing alone, reducing six-visit visible-map Chamfer distance from 10.85\,cm to 9.51\,cm and shortening median recovery delay from 11.07\,s to 9.07\,s with modest update overhead in Fig.~\ref{fig:b3_runtime}. By contrast, routing alone achieves a lower ATE of 37.23 versus 45.79\,cm.

\noindent\textbf{Second-stage fine-tuning.}
Comparing the full model with \emph{Stage~1} in Table~\ref{tab:sparse_updates} evaluates the second training stage, which combines geometric supervision and short rollouts alongside registered real revisits. Fine-tuning improves overall 3D map F-score on both datasets, although unchanged-surface accuracy falls by 2.97 percentage points on MultiScan. With the same frozen SLAM backbone, depth accuracy on exposed background and new foreground rises by 9.30 and 11.29 points on HSSD, with substantially larger gains of 42.11 and 34.20 points in held-out MultiScan rooms.

\input{tex/figures/extensive_demonstration}

\subsection{Extensive Demonstration}
Fig.~\ref{fig:extensive_demonstration} shows how RewriteSLAM updates its map as real-world indoor scenes change.
New keyframes expand the map into previously unseen regions, and later revisits rewrite existing views in place.

%% file: tex/figures/b2_memory_update.tex
\begin{figure*}[t]
    \centering
    \includegraphics[width=\textwidth]{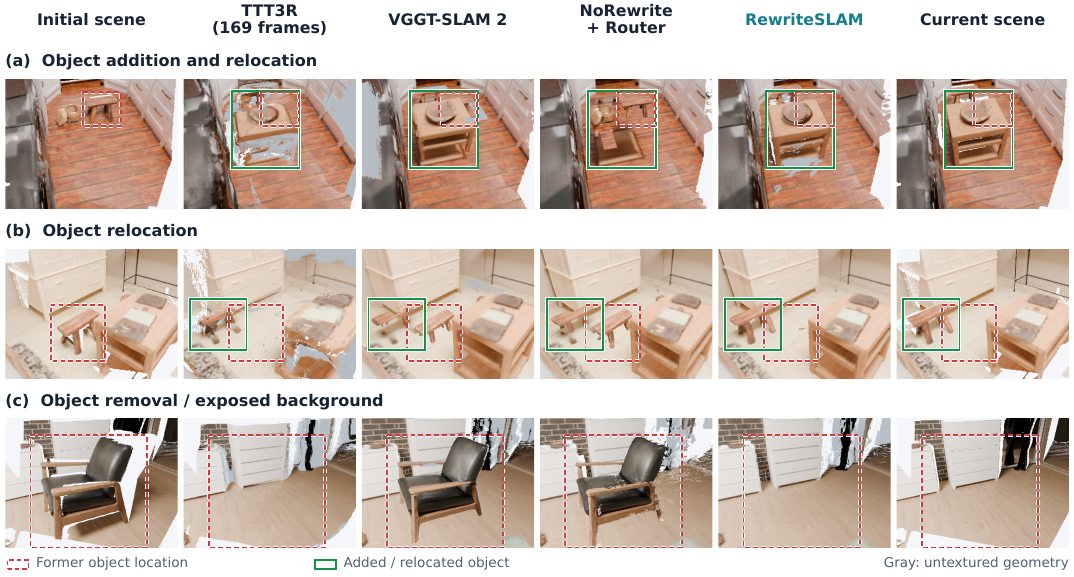}
    \caption{Reconstructions after the layout change (frame 1199). The outer columns show the initial and current ground-truth layouts. SLAM methods show complete active maps; TTT3R uses eight final-state queries after 113 inputs (169-frame sequence budget). Each row shares a viewpoint and crop. TSDF fuses predicted geometry (8 mm voxels, 4 cm truncation); offline RGB texturing uses reference cameras and depths for visibility checks.}
    \label{fig:b2_memory_update}
\end{figure*}

%% file: tex/tables/continuous.tex
\begin{table*}[t]
\centering
\caption{Continuous mapping on 20 HSSD sequences. The mean F-score averages two endpoints. Map-to-reference and reference-to-map distances measure accuracy and completeness, respectively.}
\label{tab:continuous}
\small\setlength{\tabcolsep}{3pt}
\begin{tabular*}{\textwidth}{@{\extracolsep{\fill}}l c ccc cc c@{}}
\hline
& & \multicolumn{3}{c}{Changed-region F-score at 5~cm (\%) $\uparrow$} & \multicolumn{2}{c}{Mean surface distance (cm) $\downarrow$} &\\
\cline{3-5}\cline{6-7}
Method & \shortstack{Input\\frames} & After change & After restoration & Mean & Accuracy & Completeness & \shortstack{Online ATE\\(cm) $\downarrow$}\\
\hline
CUT3R (final-state) & 169 & 29.32 & 39.30 & 34.31 & 16.98 & 21.92 & 22.14\\
TTT3R (final-state) & 169 & 54.56 & 65.99 & 60.28 & 12.07 & 9.01 & 22.11\\
\hline
SLAM-Former & 1800 & 73.83 & 82.05 & 77.94 & \textbf{2.93} & 9.32 & 8.70\\
MASt3R-SLAM & 1800 & 62.65 & 66.90 & 64.78 & 7.96 & 4.76 & \textbf{4.86}\\
VGGT-SLAM 2 & 1800 & 72.06 & 75.30 & 73.68 & 3.96 & 6.38 & --\\
SLAM-Former + GaME~(3DGS) & 1800 & 58.15 & 67.76 & 62.95 & 10.43 & \textbf{2.37} & 8.70\\
CUT3R (final-state) & 1800 & 7.19 & 14.41 & 10.80 & 25.03 & 46.79 & 52.70\\
TTT3R (final-state) & 1800 & 16.41 & 18.85 & 17.63 & 22.00 & 32.43 & 37.59\\
FILT3R (final-state) & 1800 & 19.52 & 24.63 & 22.08 & 19.47 & 25.75 & 26.15\\
\textbf{RewriteSLAM (Ours)} & 1800 & \textbf{80.19} & \textbf{82.21} & \textbf{81.20} & 3.41 & 5.96 & 7.74\\
\hline
\end{tabular*}
\end{table*}

%% file: tex/tables/revisits.tex
\begin{table}[t]
\centering
\caption{Reconstruction and localization on six OpenLORIS office revisits. Keyframe counts include the first visit.}
\label{tab:revisits}
\setlength{\tabcolsep}{3.5pt}
\begin{tabular}{lcccc}
\hline
Method &
\shortstack{Retained /\\processed\\keyframes} &
\shortstack{Visible-map\\Chamfer\\(cm)\,$\downarrow$} &
\shortstack{Median\\recovery\\delay (s)\,$\downarrow$} &
\shortstack{Per-visit\\ATE\\(cm)\,$\downarrow$} \\
\hline
SLAM-Former        & 224/224 & 12.83 & 14.18 & \textbf{39.49} \\
MASt3R-SLAM        & 94/94   & 28.65 & 17.58 & 18.05$^{\dagger}$ \\
VGGT-SLAM 2        & 272/272 & 19.93 & --    & --    \\
FILT3R             & --      & 98.19 & $\infty$ & 87.97 \\
\textbf{RewriteSLAM} & 81/224 & \textbf{9.51} & \textbf{9.07} & 45.79 \\
\hline
\end{tabular}
\vspace{2pt}
\begin{flushleft}
\footnotesize
Bold ATE compares methods with 100\% pose coverage. $^{\dagger}$MASt3R-SLAM lacks valid poses on \texttt{office1-2} (5/6 visits, 68.83\% time coverage), whereas all six visit-end maps are scored. VGGT-SLAM~2 outputs delayed keyframe poses and is excluded from online trajectory metrics. FILT3R uses a recurrent state and never recovers within tolerance.
\end{flushleft}
\end{table}

%% file: tex/figures/b3_runtime.tex
\begin{figure}[t]
    \centering
    \includegraphics[width=\columnwidth]{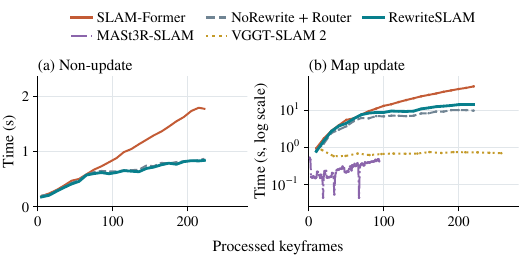}
    \caption{Online keyframe processing time on OpenLORIS under native keyframe selection. (a) Ten-keyframe bin averages excluding map updates. (b) Complete map-update steps.}
    \label{fig:b3_runtime}
\end{figure}

%% file: tex/figures/extensive_demonstration.tex
\begin{figure*}[!t]
    \centering
    \includegraphics[width=\textwidth]{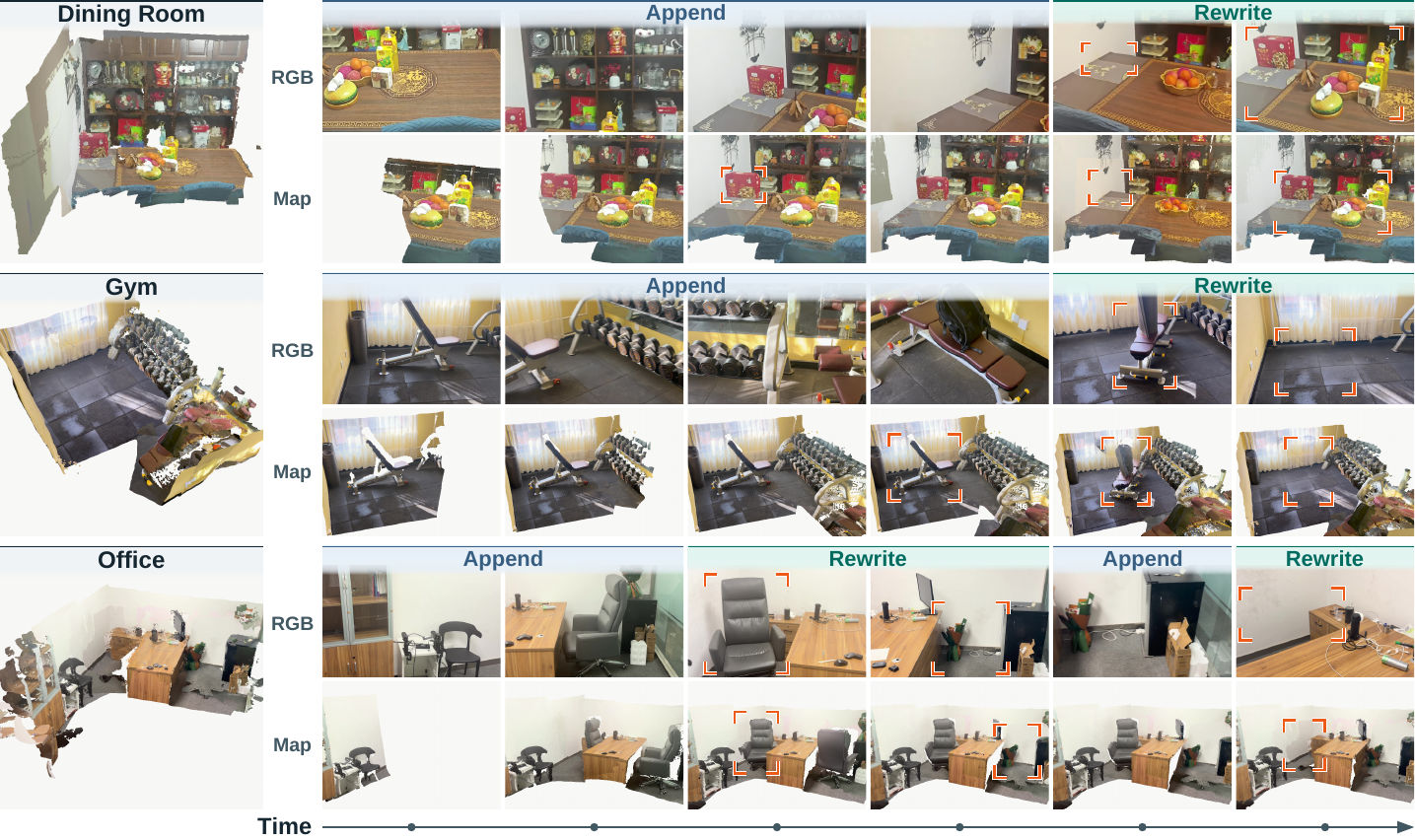}
    \caption{Online mapping in three real scenes. The left column shows the final maps. Time advances from left to right within each sequence. Each RGB keyframe appears above the resulting map. Append adds a view to memory. Rewrite updates stored views using a group of conditions, one of which is shown. Orange corners mark regions of interest. The right-hand chair in Office was mapped before the first rewrite shown.}
    \label{fig:extensive_demonstration}
\end{figure*}

%% file: tex/conclusion.tex
\section{CONCLUSIONS}
We presented RewriteSLAM, a SLAM framework that updates historical visual memory in place from sparse observations with a frozen backbone. By pairing selective view addition with feature rewriting, our approach adapts maps to scene changes, recovers newly exposed geometry, and supports revisit localization while keeping memory compact. Future work will explore localized memory updates and more robust tracking over extended deployments.

%% file: tex/appendix.tex
\appendix
\label{app:details}

\subsection{Observation Routing}
\label{app:router}

\noindent\textbf{Geometry preparation.}
We decode $\hat{\mathbf{x}}=e^{\hat\ell}(\hat u,\hat v,1)^\top$ and fit intrinsics $(f_x,f_y,c_x,c_y)$ per view by least squares on ray--pixel pairs, refitting after each refresh. A sample is evaluable if local depths are positive and meet the bound in Table~\ref{tab:app_parameters}.

\noindent\textbf{View support and routing.}
In each retained frustum, we test ray angle and resolution ratio ($c$ current, $h$ historical, $f=\sqrt{f_xf_y}$). A sample is occluded if its depth exceeds $(1+\tau)$ times the nearest current depth projected at that pixel. Away from depth edges, a match within $\tau\max(z_1,z_2)$ or a nearer sample indicates support. Farther samples require free space at the reprojected historical occluder. A match there confirms persistence. Evaluable samples are \emph{represented} if any view supports them, \emph{novel} if all reject them, and \emph{unknown} otherwise. We select motion keyframes by Euclidean distance between jointly predicted world-to-camera translations~\cite{yuan2026slamformer}. After initialization, we buffer keyframes meeting the evaluable and region bounds and append the rest. Maps refresh every ten motion keyframes and at sequence end.

\subsection{Training Supervision and Optimization}
\label{app:training}

Training and validation use disjoint ScanNet, Hypersim, and MultiScan scenes (excluding MultiScan test rooms) with 1--4 conditioning views. Fine-tuning uses two-step rollouts on real revisits throughout and on paired data for the first 1,000 updates (Table~\ref{tab:app_parameters}).

\begingroup
\setlength{\textfloatsep}{\dimexpr\textfloatsep\relax}
\begin{table}[t]
\centering
\caption{Routing, export, and training hyperparameters.}
\label{tab:app_parameters}
\footnotesize
\renewcommand{\arraystretch}{0.95}
\begin{tabular*}{\columnwidth}{@{}l@{\hspace{5pt}\extracolsep{\fill}}c@{}}
\hline
\textbf{Routing and map export} & \textbf{Setting}\\
\hline
Motion threshold / initial views & $>0.1$ native units / first 11 keyframes\\
Sampling stride / depth range & 7 per axis / $\Delta z_{3\times3}\le0.15z_{\mathrm{center}}$\\
Ray angle / resolution ratio & $\le30^\circ$ / $(f_c/z_c)/(f_h/z_h)\le1.5$\\
Tolerance $\tau$ / evaluable share & 0.08 / $\ge50\%$\\
Represented / unknown / novel & $\ge80\%$ / $\le20\%$ / $\le10\%$\\
Largest connected novel region & $\le5\%$ of evaluable samples\\
Map export confidence cutoff & map-wide 6th percentile\\
\hline
\textbf{Training} & \textbf{Setting}\\
\hline
Frozen image encoder & DINOv2 ViT-L/14, $d=1024$\\
Memory views (pre / ft) & 8,11--13,15 / 8,11,15 (pair), $\le11$ (real)\\
Fine-tuning optimizer & AdamW, batch 32, peak LR $5\times10^{-6}$\\
Fine-tuning mix $(14{:}10{:}4)$ & ScanNet/Hypersim, SceneEdit3D, revisits\\
Paired rollouts ($>1$k updates) & 2 steps (80\%) or 4 steps (20\%)\\
$(w_{\mathrm{core}},w_{\mathrm{ring}},w_{\mathrm{out}})$ in~\eqref{eq:latent_loss} & $(10,1,0.05)/1.3$\\
$(w_{\mathrm{cur}},w_{\mathrm{id}})$ & $(0.25,0.05)$\\
$(w_{\mathrm{grad}},w_{\mathrm{point}},w_{\mathrm{pose}})$ in~\eqref{eq:geometry_loss} & $(0.2,0.05,0.1)$\\
$\lambda_{\mathrm{fp}}$ in~\eqref{eq:training_loss} / $w_c$ (real, paired) & $130$ / $(0.1,1)$\\
$\lambda_{\mathrm{geo}}$, first 500 updates & $0.125\to0.5$ (linear)\\
\hline
\end{tabular*}
\end{table}

\noindent\textbf{Visibility weighting and feature losses.}
Patches with $\ge2\%$ edited pixels form the core, a $3\times3$ dilation adds the surrounding ring, and the rest lie outside. For~\eqref{eq:feature_region_loss}, target surfaces are reprojected into conditioning views using training poses and depths; a pixel is supported if an in-bounds projection matches conditioning depth $z$ within $\max(0.05,0.05z)$ and passes the occlusion check. Core weights are the supported edited-pixel fraction, ring weights take the $3\times3$ maximum, and outside weights use the view-wide fraction. All feature losses use SmoothL1 ($\beta=0.05$): $L_{\mathrm{fp}}$ averages $e_{ip}$ over all memory patches in all-current episodes, $L_{\mathrm{cur}}$ averages over already-current entries, and $L_{\mathrm{id}}$ divides the sum over verified unchanged entries by the total patches of historical entries without labeled edits; the final paired-rollout step uses $(w_{\mathrm{out}},w_{\mathrm{id}})=(0.25/1.3,0.25)$.

\noindent\textbf{Geometric losses.}
In~\eqref{eq:geometry_loss}, a shared scale minimizes L1 error on reliable camera-local points, normalizing lengths by the mean first-camera target radius. Stable support combines reliable unchanged historical and valid already-current pixels. $L_{\mathrm{depth}}$ adds the changed-region mean absolute depth error to $0.5\times$ the stable-region mean; $L_{\mathrm{point}}$ averages available regional coordinatewise-L1 means in the first-camera frame with $0.5$ weight on the stable region. $L_{\mathrm{grad}}$ takes the mean L1 error of offset-normalized 1- and 2-pixel horizontal/vertical depth differences on reliable pairs touching the 2-pixel-dilated edit mask. $L_{\mathrm{pose}}$ sums mean rotation error (radians) and mean normalized SmoothL1 translation error ($\beta=0.1$) across ordered pairs $i\neq j$.

\endgroup

\subsection{Evaluation Details}
\label{app:evaluation}

\noindent\textbf{Sparse updates.}
We align maps and poses once before filtering via $\mathrm{Sim}(3)$ and rigid ICP on unchanged surfaces. Streaming models (viewer defaults) and GaME use 11 predicted historical poses with supplied intrinsics. We test native SLAM exports plus all valid points for SLAM-Former and VGGT-SLAM~2. RewriteSLAM uses the Table~\ref{tab:app_parameters} cutoff. Masks from the 11 historical views and first current view apply to both budgets. We render 1\,cm voxels as 1\,cm-radius discs, retaining the nearest depth. We pool pixel counts over eight queries per case. Missing depths count as errors. New foreground requires post-change visibility from current and historical poses. Exposed background requires surface support and free space at the old foreground. Unchanged surfaces require input support and ground-truth $|\Delta z|\le5$\,cm (MultiScan) or $\le2$\,cm (HSSD). Using Table~\ref{tab:sparse_updates} tolerances, we average cases with $\ge100$ eligible samples per metric within rooms or environments, then equally across groups.

\noindent\textbf{Continuous HSSD mapping.}
Maps use the same pre-filter alignment. We query streaming models and render GaME (online keyframes) at eight predicted historical poses. The nearly uniform 169-frame subset includes query and evaluation times. At frames 1199 and 1799, eight-view references select observed surfaces by position and visibility on a shared ray grid with 1\,cm voxels. We average changed-region F-score (old and current locations) and nearest-neighbor distances over endpoints, sequences, and environments. Online ATE is camera-center RMSE on 56 common timestamps using each frame's first valid pose and one $\mathrm{Sim}(3)$ fit.

\noindent\textbf{OpenLORIS revisits.}
We filter visit-end maps (archived keyframes, committed VGGT-SLAM~2 submaps, or queries to FILT3R's frozen state) at default cutoffs before alignment. Per revisit, we fit $\mathrm{Sim}(3)$ to same-ray matches on archived views with reference poses, then apply rigid ICP. We mask verified humans and use disjoint alignment and scoring frames. Across 397 held-out views, we deduplicate frontmost predicted 1\,cm voxels on valid rays. We compute symmetric, unsquared Chamfer against reference voxels and average equally across revisits. For ATE, we fit $\mathrm{Sim}(3)$ per revisit to first-reported valid camera centers and compute one pooled RMSE. With the first-visit $\mathrm{Sim}(3)$ fixed, recovery requires 1\,s within 20\,cm and $10^\circ$ ($\ge5$ samples, gaps $\le0.25$\,s). We report median delay from revisit start in recording time ($\infty$ if unrecovered). Runs use one RTX~5090.